\documentclass[runningheads]{llncs}
\usepackage{graphicx}
\usepackage{times}
\usepackage{epsfig}
\usepackage{graphicx}
\usepackage{amsmath}
\usepackage[linesnumbered,ruled]{algorithm2e}
\usepackage{amssymb}
\usepackage{graphicx,subfigure}
\usepackage{threeparttable}
\usepackage[ruled]{algorithm2e}
\usepackage{algorithmic}
\usepackage{multirow}
\usepackage{xcolor}
\usepackage{epstopdf}
\usepackage{array}
\usepackage{color,soul}
\begin{document}
	\title{Structural Composite Feature Triangulation for Visual Object Search \thanks{This research was partially carried out at the Rapid-Rich Object Search (ROSE) Lab at the Nanyang Technological University, Singapore.}}
	%
	%
	\author{Sinduja Subbhuraam\inst{1}\orcidID{0000-0002-1573-0685}}
	\authorrunning{Sinduja}
	%
	\institute{Former Research Scholar, School of EEE, Nanyang Technological University, 639798. sindusubburam@gmail.com}
	\maketitle              

\begin{abstract}
This paper proposes a new Structural Composite Feature Triangulation (SCFT) framework for Visual Object Search. Visual Object Search methods often use feature matching approaches which adopt Bag-of-Words (BoW) image representation and employ Geometric Verification (GV) to check the geometric consistency of the putative matching feature pairs between the query and the database image. However, these approaches are unable to handle multiple object instances in an image and they do not utilize the joint local structural information of the matching feature pairs to perform visual search. In view of this, this paper proposes the SCFT method to address these shortcomings. Its key contributions center on the formulation and proposal of a Structural Composite Feature Triangulation method to mine and detect composite structures from Delaunay Triangulation. The composite structures perform detection and localization of multiple object instances within an image. Experimental results on the Belgalogos dataset \cite{Joly} and the Traffic sign dataset \cite{Grigorescu} demonstrate that the proposed method can detect multiple object instances, and the top retrieved images show that the proposed method is able to effectively retrieve the relevant images. The results show that SCFT achieves around 4\% increase in mean Average Precision (mAP) when compared with that obtained by state-of the-art methods for the Belgalogos dataset.

\end{abstract}

\section{Introduction}

Over the last decade, Visual Object Search based on the Bag-of-Words (BoW) approach has demonstrated good retrieval performance \cite{Joly,Xie3,Lampert,Lampert1,Fischer,Nister,Philbin,Chum,Philbin1,Lin,Mei,Arandjelovic,Jiang2,Sinduja,Jegou1,Jegou2,Jegou3,Zhao,Junqiang,Tsai,Xiaomeng2,Li,Yannis,Stefan,Bhattacharya,Ling}. Geometric Verification (GV), an important post-processing step in the Bag-of-Words (BoW) based object retrieval, has shown to improve the retrieval performance of the object search system \cite{Joly,Xie3,Lampert,Lampert1,Fischer,Nister,Philbin,Chum,Philbin1,Lin,Mei,Arandjelovic,Jiang2,Sinduja}. In the BoW approach, the local features obtained from the query and the database images are quantized into visual words. Due to the effects of quantization, the initial set of feature matches between the query and the database features consists of unreliable correspondences. Geometric Verification checks the geometric consistency of the feature matches to eliminate the false correspondences.

\indent Several GV techniques exist in the literature. Random Sample Consensus (RANSAC) \cite{Fischer} is a typical GV technique used with the BoW model \cite{Joly,Xie3,Lampert,Lampert1,Fischer,Nister,Philbin,Chum,Philbin1,Lin,Mei,Arandjelovic,Jiang2,Sinduja}. It estimates the transformation between the query and the database features belonging to the correspondences to eliminate the false matches. However, RANSAC is time consuming, hence limits the inclusion of large number of images for verification. To address this, a number of techniques \cite{Jegou1}-\cite{Ling} have been proposed to fasten the GV process. The techniques \cite{Jegou1}-\cite{Li} usually  exploit the orientation, scale, and location consistency of the feature matches to find the true matches. They either deal with individual correspondences or pairs of correspondences. The other methods \cite{Yannis}-\cite{Ling} have adopted Delaunay Triangulation. However, the methods \cite{Jegou1}-\cite{Ling} do not capture well the similar geometric structures between the query and the database image which are highly beneficial as these structures can well define the similarity between the query and the database image and also help in the detection of multiple instances of an object with varying dimensions in an image. 

\indent In this paper, a new Structural Composite Feature Triangulation (SCFT) based Geometric Verification technique has been proposed to detect similar composite structures between the query and the database image. Firstly, the proposed method finds potential subsets of reliable orientation-consistent feature pairs between the query and the database image. Such subsets of true feature pairs help in finding reliable similar structures between the query and the database image. The SCFT utilizes the joint local structural information of the orientation-consistent feature pairs to mine and detect composite geometric structures from the Delaunay Triangulation. Each composite structure, consisting of geometrically consistent adjacent delaunay triangles, helps in identifying the similar local structures between the query and the database image. The detected composite structures are used to localize multiple instances of an object with varying dimensions in an image. 

\section{Literature Review}
As mentioned above, a number of fast GV techniques \cite{Jegou1}-\cite{Ling} exist. Weak Geometric Consistency (WGC) \cite{Jegou1} is one of the techniques which exploits the orientation and scale consistency of the feature matches to find the true matches. Though WGC has shown to speed up the GV process \cite{Jegou1}-\cite{Jegou3}, it makes use of the geometric (scale and orientation) relations of the individual correspondences; therefore, it does not check for the structural similarity between the query and the database features. Capturing local structures among the features is highly beneficial as these structures can well define the similarity between the query and the database image. The enhanced WGC \cite{Zhao} is another method which includes translation in addition to the orientation and the scale information for consistency check. It integrates orientation, scale, and translation information and generates one histogram based on translation for similarity re-ranking. However, it still works on the individual correspondences. Unlike enhanced WGC which reduces the two dimensional translation vector into a single L-2 norm value, Strong Geometric Consistency (SGC) \cite{Junqiang} makes use of the original 2D translation vector. It is based on the assumption that the feature points with similar translation must have similar scale and rotation changes. It divides the matched feature pairs into groups based on their rotation angles and finds the dominant translation for each group. It then uses the number of similarly translated pairs in the largest group to represent the similarity between the two images. The 2D translation vector deals with the pairs of correspondences and adds in more information than that obtained from individual correspondences. Fast Geometric Re-ranking (FGR) \cite{Tsai} adopts the orientation/scale/location based geometric scoring method to re-rank the images. Similar to WGC, the orientation and the scale based scoring deal with the individual correspondences. The location based similarity scoring in FGR analyzes the pairwise distance ratio relations to bring in more discriminative information between the query and the database image. The ensemble of weak geometric relations \cite{Xiaomeng2} analyzes neighborhood, scaling, rotation, normalized, and relative position coherence of feature pairs to determine true correspondences. Pairwise Geometric Matching (PGM) \cite{Li} analyzes the orientation and scale relations of the individual correspondences as well as the pairs of correspondences. Though the pairwise relations provide more information to identify geometrically correct matches, they still cannot capture well the similar geometric structures between the query and the  database image. Subsequently, this would result in decrease in the retrieval performance. Due to the non-identification of reliable local structures, the existing fast GV methods cannot deal with the localization of multiple instances of an object with varying dimensions in the database image.

\indent Further, several existing methods have adopted Delaunay Triangulation (DT) for fast Geometric Verification. The method proposed in \cite{Yannis} locally groups features into triplets using multi-scale Delaunay Triangulation, represents the triplets by signatures, and stores them in an inverted file. Each triangle consists of three local features corresponding to three visual words. A signature is generated as an ordered triplet of the three visual word labels of the triangle features, in lexicographically ascending order \cite{Yannis}. Similarly, signatures are generated for all query triangles and compared with the signatures in the inverted index to identify identical signatures which determine the similarity score. Another method \cite{Stefan} utilizes the edges and the triangles formed from the local features to find the true pairs. In addition to recording the three visual words of a triangle as in \cite{Yannis}, it also records the angle between the edges and the relative orientations of the triangle. This helps in capturing the shape of the triangle. However, both the methods \cite{Yannis}, \cite{Stefan} work on the single triangle geometry which cannot reveal the similar composite structures that exist between the database and the query images. The other methods such as \cite{Bhattacharya}, \cite{Ling} also adopt the Delaunay Triangulation method. The method proposed in \cite{Bhattacharya} works on a simple idea that the putatively matched keypoints that have other putatively matched keypoints in neighborhood are more likely to be true matches. They apply DT on putatively matched keypoints and define the neighborhood of a keypoint as the keypoints that are connected to it by an edge. The number of putative matches among the neighbors of a keypoint is taken as the score. A match with the higher score gets higher priority for inclusion in the list for RANSAC verification. The method proposed in \cite{Ling} constructs the Delaunay triangles and utilizes the stable properties of Delaunay Triangulation that ensure if two images are similar, the two triangulations should share many triangles with the same vertices \cite{Ling}. Since both the methods do not adopt an initial geometric consistency check (such as use either orientation/scale/location check), more false pairs exist which affect the DT formation and further processes. Moreover, the methods don't analyze the composite structures of triangles which are even more beneficial to find true pairs.

\vspace{-0.5cm}
\begin{figure}[t!]
 	\begin{center}
 		\includegraphics[width=0.99\textwidth,height = 0.30\textheight]{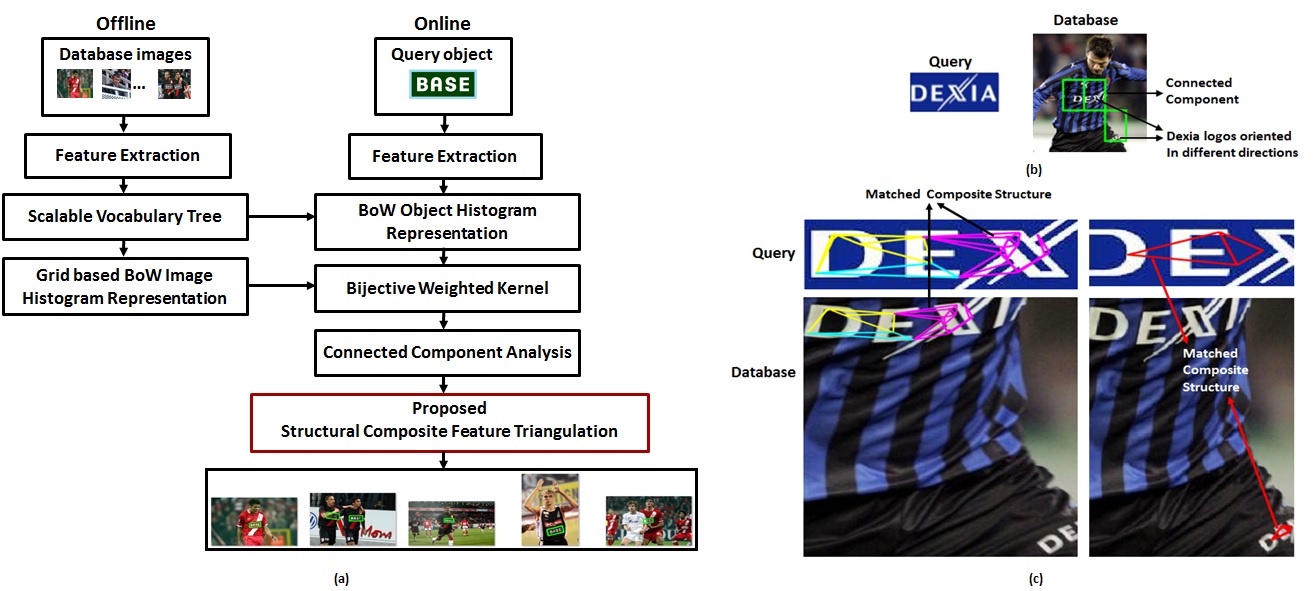} 
 	\end{center}
 \caption{(a) Visual Object Search framework with the proposed Structural Composite Feature Triangulation. (b) Query image (Dexia logo) and the database connected component (green colored rectangular connected boxes on the database image). (c) Matched composite structures detected between the query image and the database connected component. For e.g., magenta colored query and database structure is a matched composite structure.}
\label{framework1} 
\end{figure}
\vspace{0.5cm}

\section{Proposed Framework}
A typical BoW-based Visual Object Search System \cite{Sinduja} with the proposed Structural Composite Feature Triangulation (SCFT) is shown in Fig. \ref{framework1}(a). During the offline phase, the local features are extracted from the database images. The local features contain information regarding their location, affine parameters, and feature description. These features are then quantized into visual words using the Hierarchical k-means (HKM)$/$Scalable Vocabulary Tree (SVT) \cite{Nister}. As in \cite{Sinduja}, the Grid based Bag-of-Words (BoW) image histogram representation for each database image is then computed. During the online phase, the features of the query object are extracted and quantized into visual words. The BoW histogram for the query object is obtained. The Bijective Weighted Kernel (BWK) proposed in \cite{Sinduja} is used to measure the similarity between the database and the query BoW histograms. As in \cite{Sinduja}, the Connected Component Analysis (CCA) is then applied to obtain connected components. An initial shortlist is obtained using the connected component similarity score. To each of the shortlisted database images, the proposed Structural Composite Feature Triangulation is applied to validate the initial set of correspondences. The SCFT mines similar composite structures from subsets of orientation-consistent feature pairs between the query and the database image. Fig. \ref{framework1}(b) shows the query image Dexia and the connected component on the database image obtained using \cite{Sinduja}. The database connected component shows two Dexia logos oriented in different directions. Fig. \ref{framework1}(c) illustrates the similar composite structures detected between the query image (Dexia logo) and the database connected component. A matched query and database composite structure is represented using the same color. For e.g., red colored pair of query and database composite structure is a matched composite structure. The detected composite structures help in the localization of multiple object instances in the image (the details of which are discussed in the following sections). All images are best viewed in color. We have chosen images which can best illustrate each step in the proposed method. The brightness and contrast of the images have been enhanced for better viewing. The experimental settings are the same for all the images. Database connected component is mentioned as database image in the following sections.

\begin{figure}[t]
	\begin{center}
		\includegraphics[width=0.99\textwidth,height = 0.28\textheight]{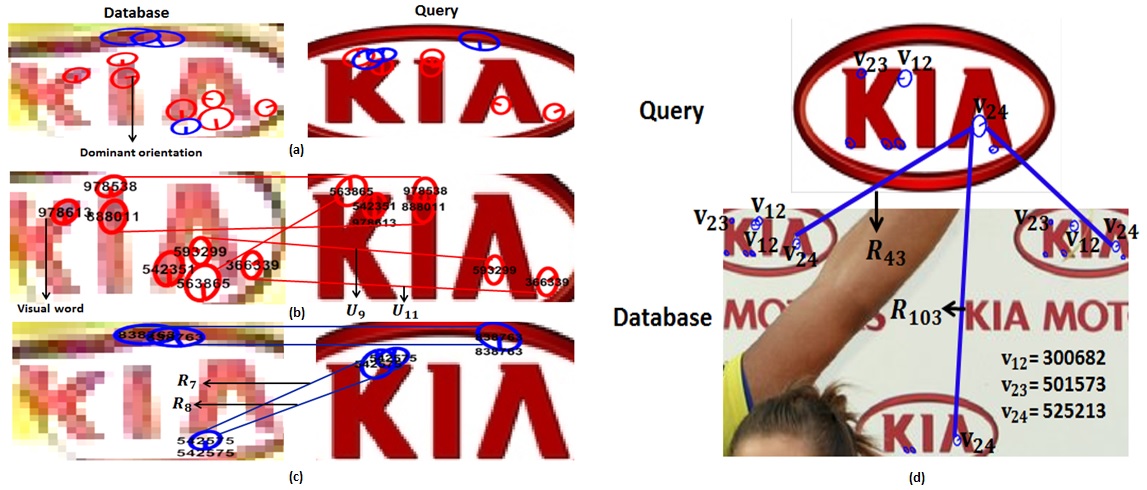}
	\end{center}
	\caption{(a) The database and the query features with their dominant orientations highlighted in red (belonging to unique correspondences) and blue (belonging to repeated correspondences). (b) Unique visual word correspondences (red lines) between the query and the database features. $978613, 888011,593299,542351,...,etc.$ are the visual words. $U_{9}$ and $U_{11}$ are the unique correspondences existing between the query and the database features mapped to the visual words $593299$ and $366339$ respectively. For illustration, only few visual word correspondences are shown. (c) Illustration of Repeated visual word correspondences (blue lines) between the query and the database features. The visual words are $542575$ and $838763$. $R_7$ and $R_8$ are the repeated correspondences existing between the query and the database features mapped to the visual word $542575$. (d) Illustration of repeated (blue) visual word correspondences for multiple instances of Kia logo in the database image. $v_{12},v_{23},$ and $v_{24}$ are the visual words. For example, $R_{43}$ and $R_{103}$ are the repeated correspondences between the query and the database features mapped to the visual word $v_{24}$. The total number of visual word correspondences are 215. For clarity, only few features and visual word correspondences are shown.}
	\label{Correspondences}
\end{figure}

\section{Unique and Repeated Correspondences} 
The initial set consists of unique and repeated visual word correspondences between the query and the database image. A unique correspondence occurs when a single query feature and a database feature are mapped to a visual word. Such an one-to-one relationship signifies that the unique correspondences suffer less from the quantization effects of the vocabulary tree. Hence, they are more reliable and contain potential number of true correspondences. The repeated correspondences represent many-to-many relationship between the query and the database features mapped to a visual word. The existence of repeated correspondences is due to the presence of repetitive features (which is quite common for objects having similar textures or structures) that are assigned to the same visual word or due to the effects of quantization. Fig. \ref{Correspondences}(a) illustrates the database and the query features with their dominant orientations. The red and the blue colored features belong to the unique and the repeated visual word correspondences respectively. Fig. \ref{Correspondences}(b) shows the unique visual word correspondences highlighted in red lines.  $978613$, $888011$, $593299$,...,etc. are the visual words. For example, a unique correspondence, $U_{11}$, exists between the query and the database feature mapped to the visual word $366339$. Fig. \ref{Correspondences}(c) shows the repeated visual word correspondences (e.g., the correspondences $R_7$ and $R_8$ between the query and database features mapped to the visual word $542575$) highlighted in blue lines.
 
\indent The repeated correspondences found for the Kia Logo in Fig. \ref{Correspondences}(d) illustrate the one-to-many correspondences (mapping from query to database), a subset of many-to-many, that occur when multiple instances of a query object exist in the database image. For example, true correspondences (e.g., $R_{43}$ and $R_{103}$) exist between the query and the database features (found for each Kia instance) mapped to the visual word $v_{24}$. Similarly, true correspondences exist for $v_{12}$ and $v_{23}$. From Fig. \ref{Correspondences}, it is observed that the repeated correspondences also have considerable number of true correspondences. Therefore, repeated correspondences must also be taken into consideration; otherwise, there will be under-utilization of the information. Further, as observed from the dominant orientations of the query and the database features in Fig. \ref{Correspondences}, true correspondences between the query and the database features exhibit consistent orientation difference. Therefore, higher emphasis can be given to database images which have more number of such correspondences. Hence, the proposed method analyzes the orientation consistency (or similarity) of the correspondences and finds potential subsets of orientation-consistent feature pairs from the unique and the repeated correspondences. Each subset exhibits consistent orientation difference. The larger the subset, the higher the possibility of having more number of true correspondences in it. Therefore, reliable similar structures can be found between the query and the database features belonging to these true correspondences. 

\section{Structural Composite Feature Triangulation} 
\begin{figure}[t]
	\begin{center}
		\includegraphics[width=0.99\textwidth,height = 0.30\textheight]{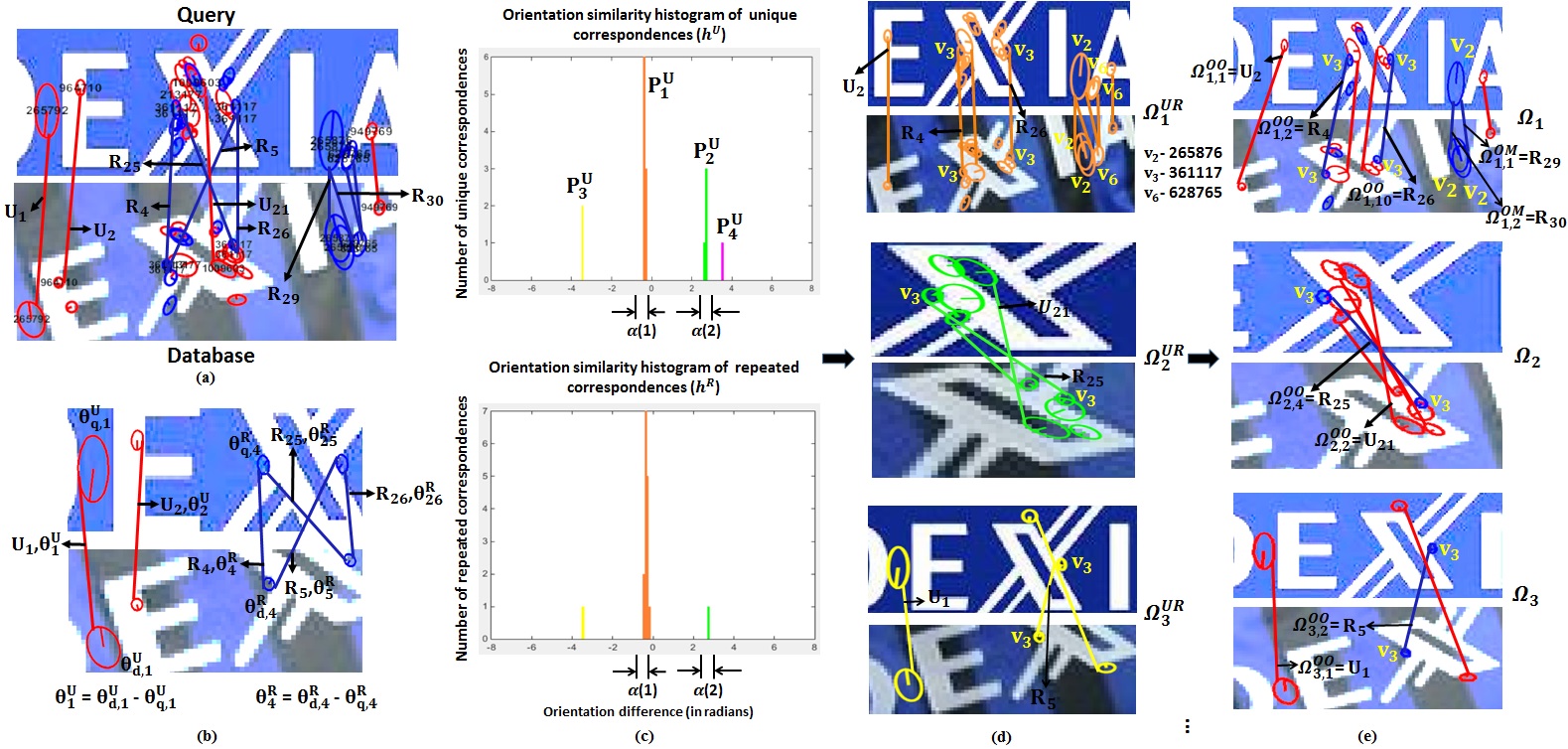}
	\end{center}
	\caption{(a) Unique ($U_1$, $U_2$, etc.) and Repeated ($R_4$, $R_5$, etc.) correspondences between the query and the database image. For clarity, only few visual word correspondences are illustrated. (b) Computation of orientation differences (e.g., $\theta^{U}_1 = \theta^{U}_{d,1} - \theta^{U}_{q,1}$, $\theta^{R}_4 = \theta^{R}_{d,4} - \theta^{R}_{q,4}$) for the unique and the repeated correspondences. (c) Orientation Similarity Histograms of the unique and the repeated correspondences. $P_1^{U}$, $P_2^{U}$, $P_3^{U}$, and $P_4^{U}$ are the local maxima peaks. $\alpha(1)$ is the bin range of $P_1^{U}$ (includes two peaks on either side of $P_1^{U}$). $\alpha(2)$ is the bin range of $P_2^{U}$. (d) Illustrates the unique and the repeated correspondences groups ($\Omega_1^{UR}$,$\Omega_2^{UR}$, etc.) belonging to each local maxima peak (along with its two adjacent peaks on either side) on $h_U$ and the corresponding matched peaks on $h_R$. $v_2$, $v_3$ and $v_6$ are the visual words. (e) Illustrates the Orientation-Consistent Feature Pair subsets (e.g., $\Omega_1$) which contain one-to-one (e.g., $\Omega_{1,1}^{OO}=U_{2}, \Omega_{1,2}^{OO}=R_{4}$) and one-to-many feature pairs (e.g., $\Omega_{1,1}^{OM}=R_{29}$, $\Omega_{1,2}^{OM}=R_{30}$) selected from the unique and repeated correspondences groups (e.g., $\Omega_1^{UR}$).}
	\label{OGC}
\end{figure}

\indent Let $\{U_m\}$  and $\{R_n\}$ be the set of unique and repeated correspondences that exist between the query and the database features. $m = 1,2,...,M$ and $n = 1,2,...,N$ where $M$ and $N$ is the number of unique and repeated correspondences respectively. Fig. \ref{OGC}(a) illustrates the unique (e.g., $U_1$, $U_2$) and the repeated visual word correspondences (e.g., $R_4$, $R_{25}$). Let $\{\theta^{U}_m\}$ and  $\{\theta^{R}_n\}$ be the corresponding sets of orientation differences for the unique and the repeated correspondences where $\theta^{U}_m = \theta^{U}_{d,m} - \theta^{U}_{q,m}$ and  $\theta^{R}_n = \theta^{R}_{d,n} - \theta^{R}_{q,n}$ respectively. $\theta^{U}_m$ represents the orientation difference between the orientations ($\theta^{U}_{d,m}$ and $\theta^{U}_{q,m}$) of the database and the query feature belonging to the $m^{th}$ unique correspondence $U_m$. While, $\theta^{R}_n$ is the orientation difference between the orientations ($\theta^{R}_{d,n}$ and $\theta^{R}_{q,n}$) of the database and the query feature belonging to the $n^{th}$ repeated correspondence $R_n$. Fig. \ref{OGC}(b) illustrates the computation of orientation differences for the unique and the repeated correspondences. For example, $U_1$ is the unique correspondence and $\theta^{U}_1 = \theta^{U}_{d,1} - \theta^{U}_{q,1}$ is the corresponding orientation difference between the database orientation ($\theta^{U}_{d,1}$) and the query orientation ($\theta^{U}_{q,1}$). Similarly, $R_4$ is the repeated correspondence between the database and the query feature. $\theta^{R}_4$ is the corresponding orientation difference between the database orientation ($\theta^{R}_{d,4}$) and the query orientation ($\theta^{R}_{q,4}$).

 \indent The database and the query feature orientations ($\theta^{U}_{d,m}$, $\theta^{U}_{q,m}$,$\theta^{R}_{d,n}$ and $\theta^{R}_{q,n}$) are obtained as follows. As already mentioned in Section 3, each detected local feature contains information about the location and the affine transformation parameters. Let A be the 2x2 affine transformation matrix. The Singular Value Decomposition (SVD)\cite{alberta} is applied on the $A$ matrix and this results in three matrices, namely, $U$, $D$ and $V$ matrices. $U=\begin{bmatrix}cos\alpha & -sin\alpha \\ sin\alpha & cos\alpha\\ \end{bmatrix}$ and $V=\begin{bmatrix}cos\beta & -sin\beta \\ sin\beta & cos\beta\\ \end{bmatrix}$ matrices are the rotation matrices and $D=\begin{bmatrix}\lambda_{1} & 0 \\ 0 & \lambda_{2}\\ \end{bmatrix}$ is the diagonal matrix where $\lambda_{1}$ and $\lambda_{2}$ are the scaling parameters. As in \cite{Andrew}, the orientation is then determined from $UV^T$. $UV^T = \begin{bmatrix} uv_{11} & uv_{12} \\ uv_{21} & uv_{22} \end{bmatrix} = \begin{bmatrix} cos(\alpha-\beta) & -sin(\alpha-\beta) \\ sin(\alpha-\beta) & cos(\alpha-\beta)\end{bmatrix}$. $tan(\alpha-\beta) = \dfrac{uv_{21}}{uv_{11}}$. The orientation, $\theta = \alpha-\beta = atan2(\dfrac{uv_{21}}{uv_{11}})$.

\subsection{Orientation-Consistent Feature Pair subsets}
\indent The orientation-consistent feature pair subset $\Omega_j$ is defined as,

\begin{equation}
\Omega_j = \{\Omega^{OO}_j \cup \Omega^{OM}_j \,\, |  \,\, \theta^{OO}_j, \theta^{OM}_j \in \alpha(j) \}, j = 1,2,...,J.
\end{equation}
\vspace{0.01cm}

\indent The feature pair subset ($\Omega_j$) consists of one-to-one orientation-consistent feature pair subset $\Omega^{OO}_j$ and one-to-many (query-to-database) orientation-consistent feature pair subset $\Omega^{OM}_j$. $\theta^{OO}_j$ represents the corresponding orientation differences of the feature pairs in $\Omega^{OO}_j$ and $\theta^{OM}_j$ represents the corresponding orientation differences of the feature pairs in $\Omega^{OM}_j$.  $\alpha(j) = [\alpha_{min}(j),\alpha_{max}(j)] $ is the bin range of the $j^{th}$ local maxima peak (the bin range includes two adjacent peaks on either side of the local maxima peak) detected on the orientation similarity histogram of the unique correspondences ($h^{U}$). $J$ is the number of local maxima peaks detected. 

\indent Let $h$ represent the orientation similarity histogram constructed using the orientation differences in $\{\theta^{U}_m\}$ and  $\{\theta^{R}_n\}$ respectively. Let $h^{U}$ represent the orientation similarity histogram constructed using the orientation differences in $\{\theta^{U}_m\}$ and let $h^{R}$ represent the orientation similarity histogram constructed using the orientation differences in $\{\theta^{R}_n\}$.   $h^{U}_k$ and  $h^{R}_k$ count the number of orientation-consistent unique and repeated correspondences in the $k^{th}$ histogram bin. Let $\{P^U_j\}$ be the set of local maxima peaks obtained from the histogram $h^{U}$. The peaks or peak values in $\{P^U_j\}$ are arranged in descending order. Let $\{b_j^{U}\}$ be the corresponding bin number or location set of the local maxima peak set $\{P^U_j\}$. Fig. \ref{OGC}(c) shows the orientation similarity histograms ($h^{U}$ and $h^{R}$) for the unique and the repeated correspondences with the detected local maxima peaks \{$P^U_1$,$P^U_2$,$P^U_3$,$P^U_4$\} highlighted in different colors on $h^{U}$ and the corresponding matched peaks on $h^{R}$. For example, $P^U_1$ denotes the dominant local maxima peak (highlighted in orange) detected on $h^{U}$. The other orange colored peaks are the adjacent peaks on either side of $P^U_1$ and $\alpha(1)$ is the bin range which includes $P^U_1$ and two peaks on either side of $P^U_1$. Soft binning (two peaks on either side of each local maxima peak are considered) is adopted to reduce the quantization effects. The corresponding orange colored peaks on $h^{R}$ are the matched peaks found using the bin range ($\alpha(1) = [\alpha_{min}(1),\alpha_{max}(1)] $). That is, the peaks in $h^R$ within the bin range $\alpha(1)$ are the orange colored peaks. In terms of bin number, $b_1^{U}$ is the bin number/location of $P_1^{U}$ and $b_1^{U}-2, b_1^{U}-1,b_1^{U}+1, b_1^{U}+2$ are the bin numbers of the adjacent peaks on either side of $P_1^{U}$.

\indent The true correspondences exhibit consistent orientation difference. As observed from Fig. \ref{Correspondences} and Fig. \ref{OGC}, unique correspondences have potential number of true correspondences; therefore, the proposed method finds the local maxima peaks from its histogram ($h^{U}$). The matching strategy between the two histograms enables the selection of repeated correspondences that have similar orientation difference as that of the unique correspondences. Therefore, the probability of obtaining true correspondences from $\{R_n\}$ is higher with the help of the matching strategy. A narrow bin size (in the experiments it is set to 0.1 radians for the Belgalogos dataset and 0.05 for the Traffic sign dataset) is chosen as it ensures finding reliable unique and repeated correspondences. If the number of unique correspondences is less than a certain threshold (set to 3 in the experiments), the local maxima peaks are obtained from $h$ which is the combined version of $h^U$ and $h^R$.

\begin{figure}[t!]
	\begin{center}
		\includegraphics[width=0.99\textwidth, height = 0.57\textwidth]{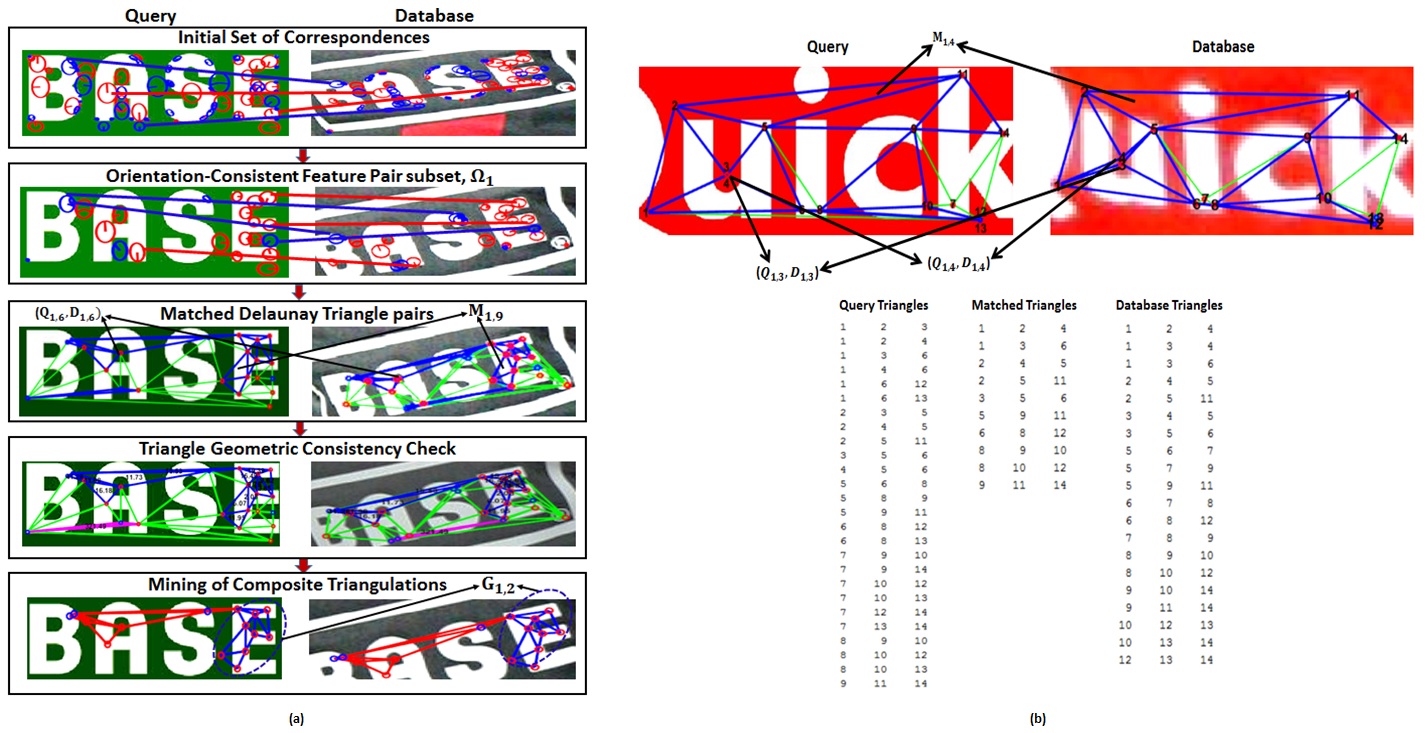}
	\end{center}
	\caption{(a) Flowchart of the proposed Structural Composite Feature Triangulation. For clarity, the first step illustrates only few visual word correspondences with lines. Similarily, the second step also illustrates few feature pairs with lines. From the second step onwards, only the feature pairs in the dominant subset $\Omega_1$ are shown for ease of illustration. From the third step, red colored circles (without the dominant orientation) represent features from the unique correspondences and blue colored circles represent features belonging to the repeated correspondences. $(Q_{1,6},D_{1,6})$ is an example of a query and database feature pair point. $M_{1,9}$ is a matched triangulation pair. $G_{1,2}$ denotes a matched composite structure. (b) Illustration of the delaunay triangles (green) and the matched triangle pairs (blue, e.g., $M_{1,4}$) in the query (Quick logo) and the database image.  $(Q_{1,3},D_{1,3})),(Q_{1,4},D_{1,4})$ are examples of one-to-many feature pairs from the unique correspondences. Query and Database triangles show the indices of each triangle formed. Matched triangles indicate the indices of the matched triangle pairs. For example, [1 2 4] is a matched triangle pair between the query and the database image.}
	\label{Flowchart_Matched_Tri}
\end{figure}

\indent Let $\Omega^{UR}_j$ be the set of correspondences selected from $\{U_m\}$ and $\{R_n\}$ such that their orientation differences in $\{\theta^{U}_m\}$  and  $\{\theta^{R}_n\}$ are within the specified bin range $\alpha(j)$. Fig. \ref{OGC}(d) shows the correspondences in each subset ($\Omega^{UR}_1$, $\Omega^{UR}_2$, etc.). For instance, the unique and repeated correspondences belonging to subset $\Omega^{UR}_1$ are highlighted in orange. Further, it is observed that each subset exhibits consistent orientation difference and the dominant subset contains more number of true correspondences. Within each subset, $\Omega^{UR}_j$, the unique and repeated correspondences are further grouped into one-to-one and many-to-many feature pairs. One-to-one pair indicates that the query feature and the database feature occur only once in the subset or the pair occurs equal number of times. If the pair occurs equal number of times, it is considered only once. For example, Fig. \ref{OGC}(d) shows the one-to-one feature pair belonging to $U_{2}$ and the one-to-one feature pairs belonging to $R_{4}$ and $R_{26}$. Many-to-many indicates that the query and the database features occur more than once in the subset. The one-to-many (query to database) and many-to-one (query to database) feature pairs are subsets of many-to-many feature pairs (e.g., the query and the database feature pairs mapped to $v_2$ (one-to-many) and $v_6$ (many-to-one) in Fig. \ref{OGC}(d)). From the experiments, it was observed that such feature pairs, especially the one-to-many (mapping from query to database) feature pairs were found to be very useful when dealing with multiple instances. For example, in the case of Kia logo in Fig. \ref{Correspondences}(b), the query feature, assigned to $v_{24}$, has true correspondences with the database feature detected in each Kia instance. Retaining such one-to-many feature pairs can help in the detection of multiple object instances in the database image. Therefore, the orientation-consistent feature pair subset $\Omega_j$ is formed by selecting the one-to-one and one-to-many feature pairs (from query to database) from $\Omega^{UR}_j$. Within the one-to-many feature pairs, a database point mapped more than once to the same query point is not considered. Considering such points resulted in negligible decrease (e.g., around 0.0002 decrease from 0.3534 (see Table 1) obtained by the proposed SCFT for the Belgalogos dataset) in mAP. Also, the rest of the many-to-many feature pairs within each $\Omega^{UR}_j$ are ignored as they were found to be not so useful or they affected the formation of composite structures. Fig. \ref{OGC}(e) illustrates the one-to-one ($\Omega^{OO}_{1,1}=U_{2}$, $\Omega^{OO}_{1,2}=R_{4}$, $\Omega^{OO}_{2,2}=U_{21}$, etc.) and one-to-many  ($\Omega^{OM}_{1,1}=R_{29}$, $\Omega^{OM}_{1,2}=R_{30}$,
etc.) orientation-consistent feature pairs in the subsets $\Omega_1$, $\Omega_2$. The corresponding orientations belong to $\theta_j^{OO}$ ($\theta^{OO}_{1,1}=\theta_{2}^{U}$, $\theta^{OO}_{1,2}=\theta_{4}^{R}$, $\theta^{OO}_{2,2}=\theta_{21}^{U}$, etc.) and $\theta_j^{OM}$ ($\theta^{OM}_{1,1}=\theta_{29}^{R}$, $\theta^{OM}_{1,2}=\theta_{30}^{R}$, etc.). It can be noted that the one-to-one and one-to-many feature pairs come from both unique and repeated correspondences. An example of one-to-many feature pairs coming from unique correspondences are the indices (3,4) found in the query and the database image for Quick logo (see Fig. \ref{Flowchart_Matched_Tri}(b) illustration). 

\indent Further, as observed from Fig. \ref{OGC}(e), taking into account the other potential local maxima peaks, apart from the dominant one, helps in retaining more number of reliable feature pairs (e.g., feature pairs mapped to $v_3$) from the unique and the repeated correspondences. The inclusion of other potential local maxima peaks allows the proposed method to handle effectively the following cases: an object with features oriented in different directions, multiple instances of an object with varying dimensions, and quantization effects which occur due to the use of a common bin size selection across all query images. 

\begin{algorithm}[t]
	\SetKwInOut{Input}{Input}
	\SetKwInOut{Output}{Output}
	\Input{$Q_j$ ,$D_j$ : $Q_j$ and $D_j$ consists of $x$ and $y$ coordinates of the query and the database features respectively.}
	\Output{$G_j$: $j^{th}$ Composite Triangulation subset.}
	\vspace{0.5cm}
	Check $Q_j$ and $D_j$ has aleast three query and database feature points\; 
	\textbf{Delaunay Triangulation (DT):} \\
	$DT^{Q}_j$ $\leftarrow$ DT($Q_j$)\; 
	$DT^{D}_j$ $\leftarrow$ DT($D_j$)\; 
	\textbf{Matched Triangle Pairs:} \\
	$M_j = DT^{Q}_j \cap DT^{D}_j$\; 
	\textbf{Triangle Geometric Consistency Check:} \\
	\textbf{for} each triangle pair (Q,D) in $M_j$ \textbf{do}  \\
	\hspace{0.4cm}$\phi^{D}$ $\leftarrow$ Database Triangle Interior angles ($\phi^{D} _1$ $\phi^{D}_2$, $\phi^{D}_3$)\;
	\hspace{0.4cm}$\phi^{Q}$ $\leftarrow$ Query Triangle Interior angles ($\phi^{Q} _1$ $\phi^{Q}_2$, $\phi^{Q}_3$)\;
	\hspace{0.4cm}$\gamma = \sum_{k=1}^{3}\mid\phi^{D}_k - \phi^{Q}_k)\mid$\; 
	\hspace{0.4cm}\textbf{if} {$\gamma >= th$} \\
	\hspace{0.5cm} \hspace{0.4cm} $M_j$  $\rightarrow$ Remove triangle pair\; 
	\hspace{0.5cm}\textbf{end}\\
	\textbf{end}\\
	\textbf{Composite Triangulations:} \\
	$G_j$ $\leftarrow$ Composite Triangulations from matched triangles in $M_j$ \;
	return $G_j$
	\caption{CompositeTriangulation($Q_j$,$D_j$)}
\end{algorithm}

\begin{figure}[t]
	\begin{center}
		\includegraphics[width=0.88\textwidth, height = 0.28\textheight]{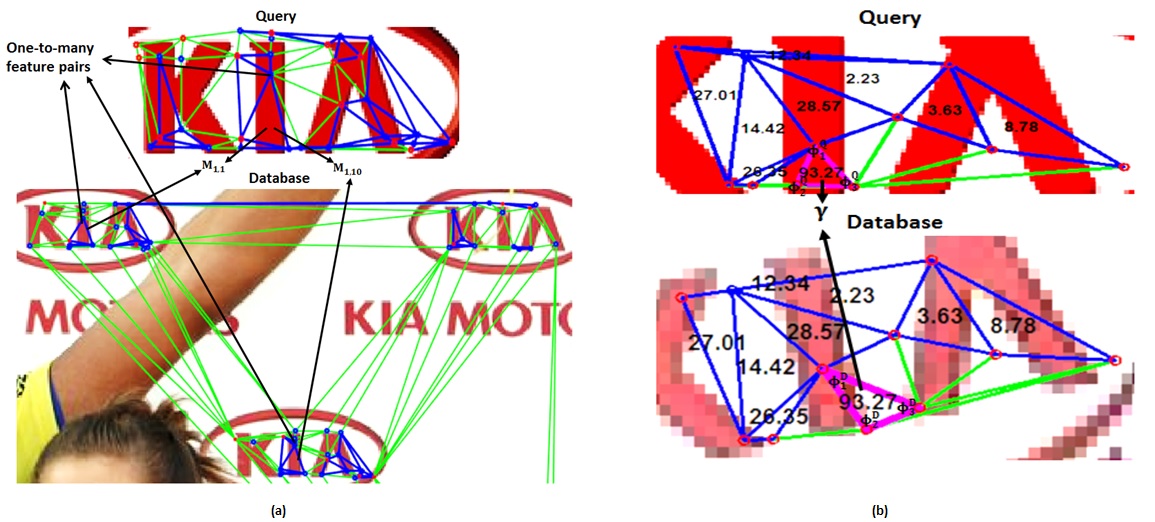}
	\end{center}
	\caption{(a) Illustration of the delaunay triangles (green) and the matched triangle pairs (e.g., $M_{1,1}$ and $M_{1,10}$, highlighted in blue) for multiple instances of Kia logo in the database image. (b) Illustration of geometrically inconsistent matched triangle pairs (pink) with their Geometric Consistency Check measure ($\gamma$) values. $\phi^{D}_1$, $\phi^{D}_2$, and $\phi^{D}_3$ are the interior angles of the database triangle. $\phi^{Q}_1$, $\phi^{Q}_2$, and $\phi^{Q}_3$ are the interior angles of the query triangle.}
	\label{MatchedTri1_Consistency}
\end{figure} 

\subsection{Mining of Composite Triangulations}
The goal of Composite Triangulation is to mine similar composite structures between the query and the database image using the joint local structural information of the orientation-consistent feature pairs. The method connects the geometrically consistent matched delaunay triangles in the query and the database image based on triangle-adjacency. This helps in identifying strong similar local structures between the query and the database image. These local structures/composite triangulations then aid in the localization of multiple object instances in an image. The flowchart in Fig. \ref{Flowchart_Matched_Tri}(a) illustrates the steps involved in obtaining the Composite Triangulations using the orientation-consistent feature pairs in the dominant subset $\Omega_1$. As mentioned in the previous sections, the first step, the initial set consists of unique and repeated correspondences. The second step identifies the orientation-consistent feature pair subsets $\Omega_j$. For ease of illustration, only the dominant subset $\Omega_1$ is shown. The Matched Delaunay Triangle pairs step (third step) in Fig. \ref{Flowchart_Matched_Tri}(a) and Fig. \ref{Flowchart_Matched_Tri}(b) illustrate the query, database, and the matched Delaunay Triangulations. Let $Q_j$ and $D_j$ consist of $x$ and $y$ coordinates of the query and database feature pairs in $\Omega_j$. $(Q_{1,6},D_{1,6})$ in the third step of Fig. \ref{Flowchart_Matched_Tri}(a) is an example of a query and database feature pair point. Similarly, $(Q_{1,3},D_{1,3})$ and $(Q_{1,4},D_{1,4})$ in Fig. \ref{Flowchart_Matched_Tri}(b) are examples of query and database feature pair points. CompositeTriangulation algorithm summarizes the sequence of steps to obtain the similar composite structures from the subsets $Q_j$ and $D_j$ respectively. The CompositeTriangulation exploits the properties of Delaunay Triangulation (DT) to find the matched triangulation subset ($M_j$) between the query ($DT^{Q}_j$) and the database ($DT^{D}_j$) delaunay triangulation subsets. A query and a database triangle is said to be matched if it shares the same delaunay vertices. The query and the database delaunay triangulations are highlighted in green and the matched triangulations (e.g., $M_{1,9}$ in Fig. \ref{Flowchart_Matched_Tri}(a) and $M_{1,4}$ in Fig. \ref{Flowchart_Matched_Tri}(b)) are highlighted in blue. Fig. \ref{Flowchart_Matched_Tri}(b) shows the indices of the query triangles ([1 2 3], [1 2 4], etc.), the database triangles ([1 2 4], [1 3 6], etc.), and the matched triangles ([1 3 6], [2 5 11], etc.) between them. If there are more than one index (e.g., 3, 4 in the Quick logo) mapped to a point, then the triangles are formed using each index ([1 2 3], [1 2 4], etc). The matched triangles enable the method to identify similar local structures between the query and the database image. If there are more number of matched triangles, it indicates that the two images share more number of similar structures. The Delaunay Triangulation is sensitive in the presence of false matches. However, the proposed orientation-consistent feature pair subsets (which contains only one-to-one and one-to-many feature pairs) help to reduce a considerable number of false matches. This enables the method to detect more number of reliable matched triangles between the query and the database image. Fig. \ref{MatchedTri1_Consistency}(a) illustrates the matched triangle pairs (e.g., $M_{1,1}$ and $M_{1,10}$) for multiple instances of Kia logo in the database image. The use of one-to-many feature pairs enables a single query triangle to find a corresponding match in almost each instance.

\indent Due to the effects of quantization, a feature can be mis-quantized to a different visual word. In such cases, a matched triangle pair may not be geometrically correct (highlighted in pink) as shown in the fourth step, the Triangle Geometric Consistency Check step in Fig. \ref{Flowchart_Matched_Tri}(a) and in Fig. \ref{MatchedTri1_Consistency}(b). The Geometric Consistency Check measure ($\gamma$) is introduced in the algorithm to identify such triangle pairs. It is based on the assumption that if the sum of the absolute difference between the interior angles of the database (e.g., $\phi^{D}_1$, $\phi^{D}_2$, $\phi^{D}_3$ in Fig.\ref{MatchedTri1_Consistency}(b)) and the query (e.g., $\phi^{Q}_1$, $\phi^{Q}_2$, $\phi^{Q}_3$ in Fig.\ref{MatchedTri1_Consistency}(b)) triangle is large, then the probabilty is high for the pair to be geometrically inconsistent. A triangle pair is considered to be geometrically inconsistent if its $\gamma$ value is greater than a certain threshold, $th$ (set to 50 in the experiments). From Fig. \ref{Flowchart_Matched_Tri}(a) and Fig. \ref{MatchedTri1_Consistency}(b), it can be observed that geometrically inconsistent pink triangle pairs have large $\gamma$ values (330.30 and 93.27). The inconsistent triangle pairs are then dropped from $M_j$.

\begin{figure}[t]
	\begin{center}
		\includegraphics[width=1\textwidth,height = 0.48\textheight]{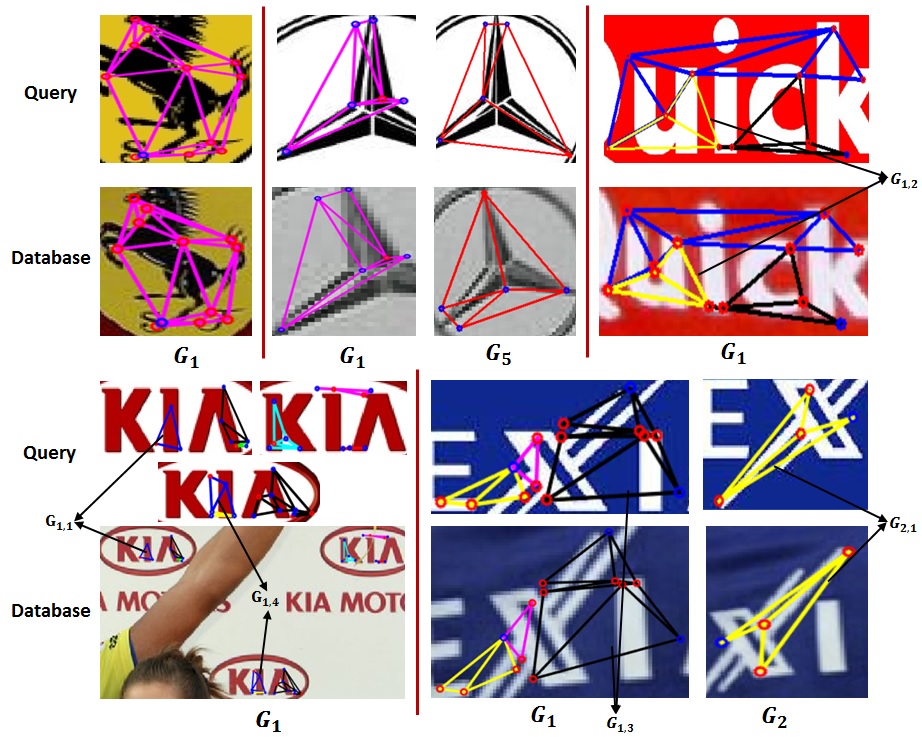}
	\end{center}
	\caption{Composite Triangulations found between the query and the database images. For example, a matched composite triangulation between the query (Ferrari logo) and the database image is highlighted in magenta. $G_{1}$ is its composite triangulation subset. For Mercedes logo, $G_{1}$ and $G_{5}$ are the composite triangulation subsets. $G_{1,2}$ is the composite structure (yellow) in the composite triangulation subset $G_{1}$ for Quick logo. For Kia logo, to illustrate the matched structures clearly, the query image is shown separately for each instance found in the database image. $G_{1,1}$ (blue) and $G_{1,4}$ (black) are the composite triangulations  belonging to the subset $G_{1}$.}
	\label{Composite_Triangulations}
\end{figure}

\begin{figure}[t!]
	\begin{center}
		\includegraphics[width=0.99\textwidth, height = 0.23\textheight]{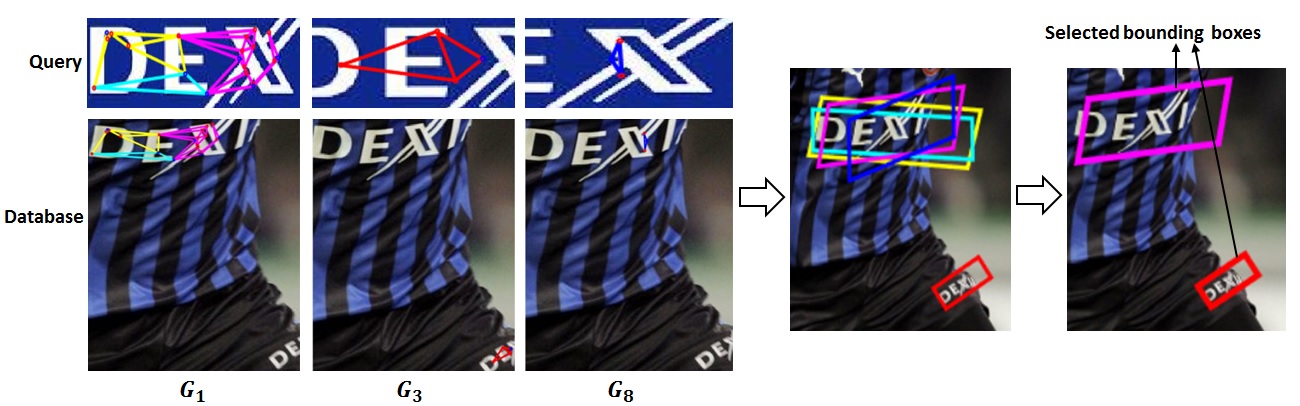}
	\end{center}
	\caption{Illustration of localization of multiple object instances using the composite structures. The intermediate image shows the bounding boxes obtained for each composite structure. The magenta and red colored bounding boxes are the selected boxes indicating the localized regions.}
	\label{TAC1}
\end{figure}

A group of triangles related to each other provides more information about the local structures of an image than that given by a single triangle. Therefore, the Composite Triangulation is proposed to connect the geometrically consistent triangles found in the database and the query image. The connectivity of the triangles is based on triangle-adjacency. In a Composite structure or triangulation, two geometrically consistent triangles are said to be adjacent if there exists a common edge between them. The matched triangles in $M_j$ are connected resulting in the formation of composite structures $G_j$ in the database and the query image. The fifth step, the Mining of Composite Triangulations in Fig. \ref{Flowchart_Matched_Tri}(a) illustrates two matched composite triangulations (highlighted in red and blue) between the query and the database image. $G_{1,2}$ denotes a matched composite structure belonging to the subset $G_1$. It can be observed that the composite structures provide more information about the local structures in the query and the database image. 

Fig. \ref{Composite_Triangulations} shows more examples of matched composite triangulations for different pairs of query and database image. Large composite triangulations indicate the existence of strong similar structures between the database and the query image. Such a strong structure can be observed for Ferrari logo wherein almost every triangle shares more than one edge among the other triangles. Further, as can be observed, the use of one-to-many feature pairs (from query to database) helps in identifying more number of similar structures for each Kia instance found in the database image ($G_{1,1}$ and $G_{1,4}$). To illustrate the matched structures clearly, the query image is shown separately for each Kia instance. Finally, the algorithm determines the score ($S_j^{G}$) for each subset $G_j$,

\begin{equation}
S_j^{G} = w_j \sum_{l=1}^{L} C^{2}_{j,l}
\end{equation}

\noindent $C(j,l)$ counts the number of geometrically consistent adjacent matched triangles belonging to the $l^{th}$ composite triangulation found in $G_j$. $L$ denotes the total number of matched Composite Triangulations found in the subset $G_j$. The weight $w_j = 2^{-(j-1)}$ is assigned in the order of decreasing importance with the highest weight to the dominant subset $G_1$ as they contain potential number of true correspondences. The weights are not changed if the local maxima peak values of the subsets are the same. For example, let the set of local maxima peaks from unique correspondences be $\{P_{1}^{U},P_{2}^{U},P_{3}^{U},P_{4}^{U}\}= \{12, 2, 2, 1\}$. Then the corresponding weights are $\{2^{0},2^{-1},2^{-1},2^{-2}\}$ respectively. That is, since $P_2^{U}$ and $P_3^{U}$ have same peak values, they have the same weights assigned to them.
$S_{l,j} = w_j C^{2}(j,l)$ denotes the score for each matched composite structure found in $G_j$. Atleast a single matched triangle is necessary to assign the score for the database connected component. The score for the connected component ($S_{\Omega}$) in the database image is then obtained as $\sum_{j=1}^{J} S_j^{G}$. If there are more than one connected component in the database image, the final score for the database image is the maximum of the scores of the connected components.

Fig. \ref{TAC1} illustrates the steps involved in obtaining the bounding boxes for the localization of the object instances. Each composite triangulation is used to localize an object. The orientation-consistent feature pairs (x and y coordinates of the database and query triangulations) in each triangulation estimate an affine transform \cite{Marco} to localize the object. If the bounding boxes are overlapping, the bounding box with the highest score $S_{l,j}$ is chosen.

\section{Experimental Results}
The proposed method is evaluated on the Belgalogos dataset \cite{Joly} consisting of 10,000 images and Traffic sign dataset \cite{Grigorescu} consisting of 48 images. The Bijective Weighted Kernel and Connected Component Analysis (BWK-CCA) visual object search framework \cite{Sinduja} is used. The RANSAC part in BWK-CCA is replaced by the proposed Structural Composite Feature Triangulation (SCFT) method. Local features are extracted by the Hessian-Laplace affine detector \cite{Mikolajczyk} and represented by the SIFT \cite{Lowe} descriptors. The local features and the descriptors are extracted using the functions in \cite{Vedaldi} with the default parameters. The descriptors are used to construct a Scalable Vocabulary Tree (SVT) \cite{Nister} consisting of 1 million visual words for the Belgalogos dataset. For the Traffic sign dataset, the SVT consists of 1000 and 10000 visual words. Also, the Traffic sign dataset is combined with Belgalogos dataset and the SVT is constructed with 100000 visual words (the next paragraph explains in detail the AP and mAP for the two datasets). Similar to \cite{Sinduja}, the proposed method is applied on each connected component. The algorithms are implemented using VLFeat library \cite{Vedaldi}. The local maxima peaks are selected such that any two peaks are atleast at some Minimum Peak Distance (in the experiments, it is set to 2) apart. This is done to avoid the selection of less potential smaller peaks whose feature pairs might affect the triangulation formation and localization. The main parameters used in the SCFT are three, namely, Minimum Peak Distance, Bin Size (mentioned in Section 5.1), and Geometric Consistency Check measure threshold (mentioned in Section 5.2).

\begin{table}[t]
	\vspace{0.56cm}
	\renewcommand{\arraystretch}{1.3}
	\caption{Retrieval performance comparison of the proposed SCFT with RANSAC (th=5) \cite{Sinduja}, RANSAC (th=3) \cite{Sinduja}, Fast Geometric Re-ranking (FGR) \cite{Tsai}, Pairwise Geometric Matching (PGM) \cite{Li}, and Delaunay Triangulation (DT) \cite{Ling} for the 11 query logos in the Belgalogos dataset \cite{Joly}. RANSAC in \cite{Sinduja} uses an inlier threshold (th) of 5. For the proposed SCFT, atleast a single matched triangle is necessary to assign a score for the database image or database connected component. For FGR, PGM, and DT, the threshold is set to 3. Table shows the AP and mAP values for the above mentioned five methods.}
	\centering
	\scalebox{0.60}{
		\begin{tabular}{|c|c|c|c|c|c|c|}                                      \hline
			\raisebox{-0.2\height}{\textbf{LOGOS}}& 
			\raisebox{-0.3\height}{\textbf{RANSAC (th=5) \cite{Sinduja}}}& 
			\raisebox{-0.3\height}{\textbf{RANSAC (th=3) \cite{Sinduja}}}&
			\raisebox{-0.3\height}{\textbf{FGR \cite{Tsai}}}&
			\raisebox{-0.3\height}{\textbf{PGM \cite{Li}}}&
			\raisebox{-0.3\height}{\textbf{DT \cite{Ling}}}& 
			\raisebox{-0.3\height}{\textbf{Proposed SCFT}}\\
			\hline 
			\raisebox{-0.3\height}{\includegraphics[width=0.06\textwidth, height=4mm]{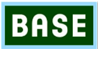}}&
			\raisebox{-0.5\height}{0.469} &
			\raisebox{-0.5\height}{\textbf{0.502}} &
			\raisebox{-0.5\height}{0.473}&
			\raisebox{-0.5\height}{0.472}&
			\raisebox{-0.5\height}{0.450}&
			\raisebox{-0.5\height}{0.455}\\
			\hline
			\raisebox{-0.6\height}{\includegraphics[width=0.06\textwidth, height=5mm]{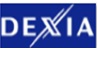}} &  
			\raisebox{-0.5\height}{0.470} &
			\raisebox{-0.5\height}{\textbf{0.488}} &
			\raisebox{-0.5\height}{0.476}&
			\raisebox{-0.5\height}{0.457}&
			\raisebox{-0.5\height}{0.444}&
			\raisebox{-0.5\height}{0.471}\\
			\hline	
			\raisebox{-0.5\height}{\includegraphics[width=0.04\textwidth, height=5mm]{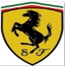}} &  
			\raisebox{-0.5\height}{0.040} &
			\raisebox{-0.5\height}{0.060} &
			\raisebox{-0.5\height}{\textbf{0.092}}&
			\raisebox{-0.5\height}{\textbf{0.092}}&
			\raisebox{-0.5\height}{0.062}&
			\raisebox{-0.5\height}{\textbf{0.092}}\\
			\hline
			\raisebox{-0.5\height}{\includegraphics[width=0.06\textwidth, height=5mm]{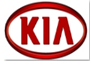}} &
			\raisebox{-0.5\height}{0.522} &
			\raisebox{-0.5\height}{0.563} &
			\raisebox{-0.5\height}{\textbf{0.566}}&
			\raisebox{-0.5\height}{0.509}&
			\raisebox{-0.5\height}{0.552}&
			\raisebox{-0.5\height}{0.549}\\
			\hline
			\raisebox{-0.3\height}{\includegraphics[width=0.05\textwidth, height=4mm]{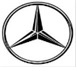}}& 
			\raisebox{-0.3\height}{\textbf{0.237}} &
			\raisebox{-0.3\height}{0.200} &
			\raisebox{-0.3\height}{0.064}&
			\raisebox{-0.3\height}{0.128}&
			\raisebox{-0.3\height}{0.085}&
			\raisebox{-0.3\height}{0.195}\\
			\hline	
			\raisebox{-0.3\height}{\includegraphics[width=0.05\textwidth, height=4mm]{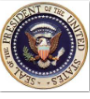}}& 
			\raisebox{-0.3\height}{0.714} &
			\raisebox{-0.3\height}{\textbf{0.857}} &
			\raisebox{-0.3\height}{0.425}&
			\raisebox{-0.3\height}{0.654}&
			\raisebox{-0.3\height}{0.383}&
			\raisebox{-0.3\height}{\textbf{0.857}}\\
			\hline	
			\raisebox{-0.3\height}{\includegraphics[width=0.05\textwidth, height=4mm]{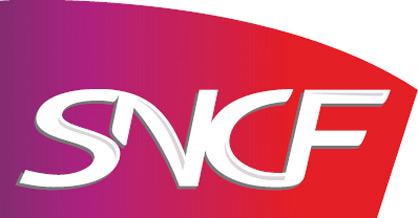}}& 
			\raisebox{-0.3\height}{0.328} &
			\raisebox{-0.3\height}{0.214} &
			\raisebox{-0.3\height}{0.372}&
			\raisebox{-0.3\height}{0.458}&
			\raisebox{-0.3\height}{0.458}&
			\raisebox{-0.3\height}{\textbf{0.500}}\\
			\hline	
			\raisebox{-0.3\height}{\includegraphics[width=0.04\textwidth, height=4mm]{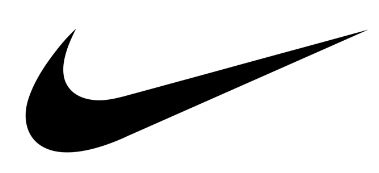}}& 
			\raisebox{-0.3\height}{0} &
			\raisebox{-0.3\height}{0.006} &
			\raisebox{-0.3\height}{0.006}&
			\raisebox{-0.3\height}{0.011}&
			\raisebox{-0.3\height}{0.002}&
			\raisebox{-0.3\height}{\textbf{0.014}}\\
			\hline	
			\raisebox{-0.3\height}{\includegraphics[width=0.04\textwidth, height=4mm]{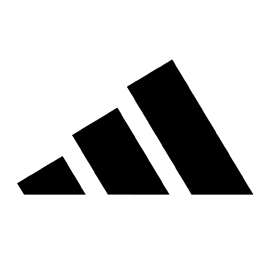}}& 
			\raisebox{-0.3\height}{0.009} &
			\raisebox{-0.3\height}{0.006} &
			\raisebox{-0.3\height}{\textbf{0.094}}&
			\raisebox{-0.3\height}{0.068}&
			\raisebox{-0.3\height}{0.045}&
			\raisebox{-0.3\height}{0.066}\\
			\hline	
			\raisebox{-0.3\height}{\includegraphics[width=0.04\textwidth, height=4mm]{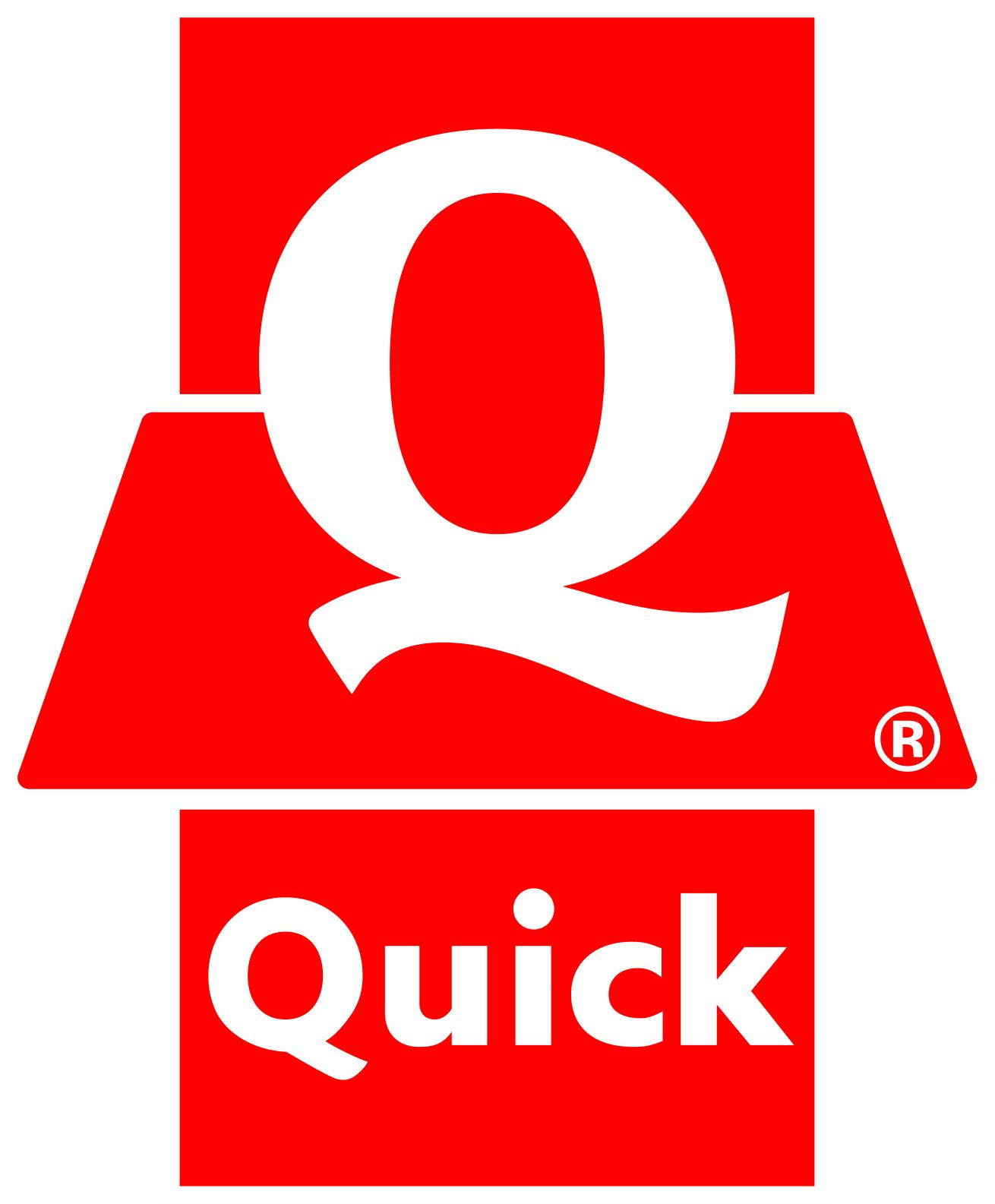}}& 
			\raisebox{-0.3\height}{0.164} &
			\raisebox{-0.3\height}{0.113} &
			\raisebox{-0.3\height}{0.226}&
			\raisebox{-0.3\height}{0.239}&
			\raisebox{-0.3\height}{0.182}&
			\raisebox{-0.3\height}{\textbf{0.269}}\\
			\hline	
			\raisebox{-0.3\height}{\includegraphics[width=0.04\textwidth, height=4mm]{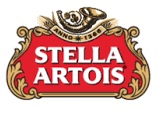}}& 
			\raisebox{-0.3\height}{0.330} &
			\raisebox{-0.3\height}{0.318} &
			\raisebox{-0.3\height}{0.381}&
			\raisebox{-0.3\height}{0.336}&
			\raisebox{-0.3\height}{0.309}&
			\raisebox{-0.3\height}{\textbf{0.420}} \\
			\hline
			\hline
			\raisebox{-0.3\height}{\textbf{mAP}} & 
			\raisebox{-0.3\height}{0.298} & 
			\raisebox{-0.3\height}{0.302} &
			\raisebox{-0.3\height}{0.288}&
			\raisebox{-0.3\height}{0.311}&
			\raisebox{-0.3\height}{0.270}&
			\raisebox{-0.3\height}{\textbf{0.353}} \\
			\hline			
		\end{tabular}
	}
	\label{Table}
	\vspace{0.02cm}
\end{table}

\begin{table}[t!]
	\vspace{0.26cm}
	
	\caption{Retrieval performance of the proposed SCFT for the 3 traffic signs in the I. Traffic sign dataset (Visual Word Vocabulary size = 1000), II. Traffic sign dataset (Visual Word Vocabulary size = 10000), and III. Traffic sign dataset + Belgalogos dataset (Visual Word Vocabulary size = 100000). RANSAC \cite{Sinduja} uses an inlier threshold (th) of 5. The Visual Word Vocabulary size (100000) is the same as used in III. Table shows the AP and mAP values for the above mentioned four methods.} 
	\centering
	\scalebox{0.80}{
		\begin{tabular}{|c|c|c|c|c|c|c|c|}                               \hline
			\raisebox{-0.2\height}{\textbf{LOGOS}}& 
			\raisebox{-0.3\height}{\textbf{I}} & 
			\raisebox{-0.3\height}{\textbf{II}} & 
			\raisebox{-0.3\height}{\textbf{III}} &
			\raisebox{-0.3\height}{\textbf{RANSAC \cite{Sinduja}}} \\ 
			\hline 
			\raisebox{-0.2\height}{\includegraphics[width=0.04\textwidth, height=3mm]{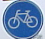}}&
			\raisebox{-0.3\height}{0.697} &
			\raisebox{-0.3\height}{\textbf{0.824}} &
			\raisebox{-0.3\height}{0.588}&
			\raisebox{-0.3\height}{0.588}\\
			\hline
			\raisebox{-0.3\height}{\includegraphics[width=0.04\textwidth, height=3mm]{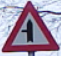}} &  
			\raisebox{-0.3\height}{0.524} &
			\raisebox{-0.3\height}{\textbf{0.667}} &
			\raisebox{-0.3\height}{0.144} &
			\raisebox{-0.3\height}{0.107}\\
			\hline	
			\raisebox{-0.3\height}{\includegraphics[width=0.04\textwidth, height=3mm]{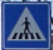}} &  
			\raisebox{-0.3\height}{0.567} &
			\raisebox{-0.3\height}{\textbf{0.952}} &
			\raisebox{-0.33\height}{0.410} &
			\raisebox{-0.33\height}{0.458}\\
			\hline
			\hline	
			\raisebox{-0.3\height}{\textbf{mAP}} &  
			\raisebox{-0.3\height}{0.596} &
			\raisebox{-0.3\height}{\textbf{0.814}} &
			\raisebox{-0.3\height}{0.381} &
			\raisebox{-0.3\height}{0.385}\\
			\hline	
		\end{tabular}
	}
	\label{Table1}
	\vspace{0.01cm}
\end{table}

\begin{table}[t]
	\vspace{0.26cm}
	\renewcommand{\arraystretch}{1.3}
	\caption{Retrieval performance of the proposed SCFT for different values of Minimum Peak Distance. The Belgalogos dataset is used.}
	\centering
	\scalebox{0.70}{
		\begin{tabular}{|c|c|c|c|c|c|c|c|c|}               
			\hline
			\raisebox{-0.4\height}{\textbf{Minimum Peak Distance}}& 
			\raisebox{-0.4\height}{\textbf{0}} &
			\raisebox{-0.4\height}{\textbf{0.2}} &
			\raisebox{-0.4\height}{\textbf{0.4}} &
			\raisebox{-0.4\height}{\textbf{0.6}}&
			\raisebox{-0.4\height}{1}&
			\raisebox{-0.4\height}{\textbf{2}} &
			\raisebox{-0.4\height}{\textbf{2.5}} &
			\raisebox{-0.4\height}{\textbf{3}} \\
			\hline			
			\raisebox{-0.4\height}{\textbf{mAP}} &
			\raisebox{-0.4\height}{0.352} &
			\raisebox{-0.4\height}{0.352} &
			\raisebox{-0.4\height}{0.352} &
			\raisebox{-0.4\height}{0.352}&
			\raisebox{-0.4\height}{0.352}&
			\raisebox{-0.4\height}{0.353} &
			\raisebox{-0.4\height}{0.353} &
			\raisebox{-0.4\height}{\textbf{0.354}} \\
			\hline
		\end{tabular}
	}
	\label{Table2}
	\vspace{0.1cm}
\end{table}

\begin{table}[t]
	\vspace{0.26cm}
	\renewcommand{\arraystretch}{1.3}
	\caption{Retrieval performance of the proposed SCFT for different values of bin size. The Belgalogos dataset is used.}
	\centering
	\scalebox{0.70}{
		\begin{tabular}{|c|c|c|c|c|c|}               
			\hline
			\raisebox{-0.4\height}{\textbf{Bin size}}& 
			\raisebox{-0.4\height}{\textbf{0.1}} &
			\raisebox{-0.4\height}{\textbf{0.15}} &
			\raisebox{-0.4\height}{\textbf{0.2}} &
			\raisebox{-0.4\height}{\textbf{0.25}}&
			\raisebox{-0.4\height}{\textbf{3}} \\
			\hline			
			\raisebox{-0.4\height}{\textbf{mAP}} &
			\raisebox{-0.4\height}{\textbf{0.353}} &
			\raisebox{-0.4\height}{0.343} &
			\raisebox{-0.4\height}{0.341} &
			\raisebox{-0.4\height}{0.345} &
			\raisebox{-0.4\height}{0.336} \\
			\hline
		\end{tabular}
	}
	\label{Table3}
	\vspace{0.1cm}
\end{table}

\begin{table}[t!]
	\renewcommand{\arraystretch}{1.3}
	\caption{mAP values obtained for the local maxima peaks from $h$ and for the local maxima peaks from $h^{U}$ (proposed in SCFT) for the 11 query logos in the Belgalogos dataset.}
	\centering
	\scalebox{0.70}{
		\begin{tabular}{|c|c|c|}                                      
			\hline
			\textbf {} & 
			\textbf{Local maxima peaks from $h$} & 
			\textbf{Local maxima peaks from $h^{U}$}\\
			\hline                              
			\raisebox{-0.2\height}{\textbf{mAP}} & 
			\raisebox{-0.2\height}{0.349} & 
			\raisebox{-0.2\height}{\textbf{0.353}}\\
			\hline			
		\end{tabular}
	}
		\label{Table4}
		\vspace{0.0001cm}
\end{table}

 \indent The proposed method is evaluated using Average Precision (AP) and mean Average Precision (mAP). Top 100 retrieved images are used for the evaluation of the Belgalogos dataset. Top 20 images are used for the evaluation of the Traffic Road sign dataset. Table \ref{Table} shows the AP and the mAP values obtained by RANSAC (th=5) \cite{Sinduja}, RANSAC (th=3) \cite{Sinduja}, FGR \cite{Tsai}, PGM \cite{Li}, DT \cite{Ling}, and the proposed SCFT for the 11 query logos. The eleven logos are obtained from Google. The visual word vocabulary size is 1 million. For the proposed SCFT, atleast a single matched triangle is necessary to assign a score for the database image or database connected component. Similar to SCFT, the RANSAC part in BWK-CCA is replaced by FGR, PGM, and DT. For the three methods, the threshold is set to 3. That is, atleast 3 database points are needed for the object localization and scoring. Scoring is done as per \cite{Tsai}, \cite{Li}, and \cite{Ling}. The Orientation geometric scoring method is implemented for FGR. The results in Table \ref{Table} show that the proposed method can achieve around $5\%$ improvement over that obtained by RANSAC in \cite{Sinduja}. For the method RANSAC (th=5) in BWK-CCA \cite{Sinduja}, only for the first 6 logos, the AP and mAP values are shown in \cite{Sinduja}. For the rest of the logos, the results are shown here. Similarly, for RANSAC (th=3), the results are shown here. Further, it can be observed that SCFT achieves a $4\%$ increase in mAP when compared with that obtained by FGR, PGM, and DT respectively. Moreover, due to the non-identification of composite structures, FGR, PGM, and DT cannot deal with the localization of multiple instances of an object with varying dimensions in an image. Table \ref{Table1} shows the AP and the mAP values obtained by the proposed SCFT for the 3 traffic signs in the Traffic sign dataset. The 3 traffic signs are obtained from the dataset itself. For the evaluation, the visual word vocabulary sizes used are 1000 (trained with 48 Traffic sign images), 10000 (trained with 48 Traffic sign images), and 100000 (trained with 10048 images = 48 Traffic sign images + 10000 Belgalogos images). It can be observed that as the visual word vocabulary size increases (from 1000 to 10000), a higher mAP is obtained. The decrease in mAP for the proposed SCFT for the vocabulary size of 100000 is because of the addition of Belgalogos dataset which has considerable number of structures that mimic the three traffic sign queries, namely bike, crossing, and pedesterian. RANSAC \cite{Sinduja} uses the same visual word vocabulary size of 100000 as in III. The mAP obtained by RANSAC \cite{Sinduja} is almost same as that obtained by the proposed SCFT. Table \ref{Table2} shows the mAP values obtained by the proposed SCFT for different values of Minimum Peak Distance (MPD) for the Belgalogos dataset. It can be observed that there is not much variation in the mAP for different values of MPD. The slightly lower mAP for MPD of values 0, 0.2, 0.4, etc., is because of the inclusion of smaller peaks which affects the formation of Delaunay Triangulation and the scoring of the triangulations. Table \ref{Table3} shows the mAP values obtained by the proposed SCFT for different values of bin size for the Belgalogos dataset. From  Table \ref{Table3}, it can be observed that a narrow bin size of 0.1 radians has achieved a higher mAP when compared with that obtained by the other bin sizes. A narrow bin size ensures finding groups of reliable unique and repeated correspondences and helps localizing multiple instances of the object with varying dimensions in an image. Table \ref{Table4} shows the mAP values obtained for the local maxima peaks obtained from the histogram $h$ and for the local maxima peaks from the histogram of unique correspondences $h^{U}$ (proposed in SCFT). It can be observed that the latter shows a slight increase in mAP when compared with that obtained using the histogram $h$.
 
 \begin{table}[t!]
 	\vspace{0.26cm}
 	\renewcommand{\arraystretch}{1.3}
 	\caption{Retrieval performance comparison of the I. Proposed SCFT (local maxima peaks from unique correspondences histogram) with II. Histogram top peak with adjacent peaks and III. Histogram top 3 peaks with adjacent peaks.}
 	\centering
 	\scalebox{0.95}{
 		\begin{tabular}{|c|c|c|c|c|}         
 			\hline
 			\raisebox{-0.2\height}{}&
 			\raisebox{-0.4\height}{\textbf{I}} & 
 			\raisebox{-0.4\height}{\textbf{II}} & 
 			\raisebox{-0.4\height}{\textbf{III}}\\
 			\hline
 			\raisebox{-0.3\height}{\textbf{mAP}} & 
 			\raisebox{-0.3\height}{\textbf{0.353}} & 
 			\raisebox{-0.3\height}{0.332} &
 			\raisebox{-0.3\height}{0.343}\\
 			\hline			
 		\end{tabular}
 	}
 	\label{Table5}
 	\vspace{0.001cm}
 \end{table}
 
 \begin{figure}[t!]
 	\begin{center}
 		\includegraphics[width=0.55\textwidth,height = 0.15\textheight]{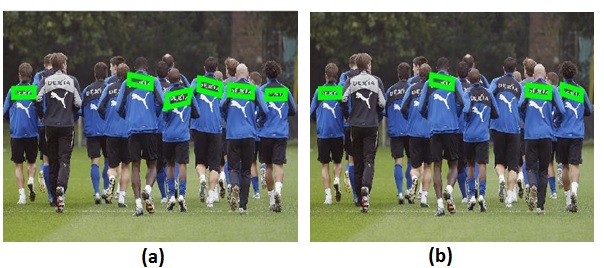}
 	\end{center}
 	\caption{(a) Illustration of the localizations obtained using the proposed SCFT method (local maxima peaks from histogram of unique correspondences). (b) Illustration of the localizations obtained using histogram top peak. For both the peak selection methods, adjacent peaks are included.}
 	\label{Localizations_I_II}
 \end{figure}

\indent Table \ref{Table5} and \ref{Table6} show the mAP values for different histogram peak selection methods for the Belgalogos and the Traffic sign datasets respectively. The first one is the proposed SCFT which uses local maxima peaks from the unique correspondence histogram (2 adjacent peaks on either side of the maxima peak are included as mentioned in Section 4.1) to select the potential peaks. This method is compared with the rest of the methods. For all the methods, adjacent peaks are included and the peaks are arranged in descending order. 

\indent The second method uses the top peak from the histogram along with its adjacent peaks. In Table \ref{Table5}, for method II, when compared with method I, it is observed that the mAP is low. This is because the logos have feature pairs whose orientation differences fall in the other potential peaks. The method II does not utilize the other potential peaks. Fig. \ref{Localizations_I_II}(a) shows the localizations achieved by the proposed SCFT and Fig. \ref{Localizations_I_II}(b) shows the localizations obtained by the second method (histogram top peak). Since the proposed SCFT uses the other potential peaks apart from the top peak, it is able to localize multiple instances of the Dexia logo in the database image. This shows the need to incorporate other potenial peaks apart from the top peak. The third method is similar to the second method except that it selects top 3 peaks with its adjacent peaks. A correct localization depends on the true feature pairs present in the selected peaks. Based on the true feature pairs, there is an increase or decrease in the mAP. From Table \ref{Table5}, it is observed that the proposed SCFT achieves a better mAP than the third method. Also, since only the top 3 peaks are selected, as explained for the second method, method III also might not localize some of the object instances.

\indent The same three methods are evaluated on the Traffic sign dataset (Table \ref{Table6}). Method II (which is the histogram top peak selection) achieves an mAP of 0.758 which is the lowest when compared with those of other methods. As mentioned before, this is because of the insufficient number of potential peaks selected. Based on the analysis, it is observed that using the local maxima peaks (proposed in SCFT) achieves a reasonably good mAP for both the datasets.

\begin{table}[t!]
	\vspace{0.26cm}
	
	\caption{The evaluation of the three methods mentioned in Table \ref{Table5} on the Traffic sign dataset. The visual word vocabulary size is 10000.} 
	\centering
	\scalebox{0.80}{
		\begin{tabular}{|c|c|c|c|c|c|c|}                               \hline
			\raisebox{-0.2\height}{}& 
			\raisebox{-0.3\height}{\textbf{I}} & 
			\raisebox{-0.3\height}{\textbf{II}} & 
			\raisebox{-0.3\height}{\textbf{III}}\\
			\hline 
			\raisebox{-0.3\height}{\textbf{mAP}} &  
			\raisebox{-0.3\height}{\textbf{0.814}} &
			\raisebox{-0.3\height}{0.758} &
			\raisebox{-0.3\height}{\textbf{0.814}}\\
			\hline	
		\end{tabular}
	}
	\label{Table6}
	\vspace{0.05cm}
\end{table}

\begin{figure*}[t!]
	\begin{center}
		\includegraphics[width=0.99\textwidth,height = 0.43\textheight]{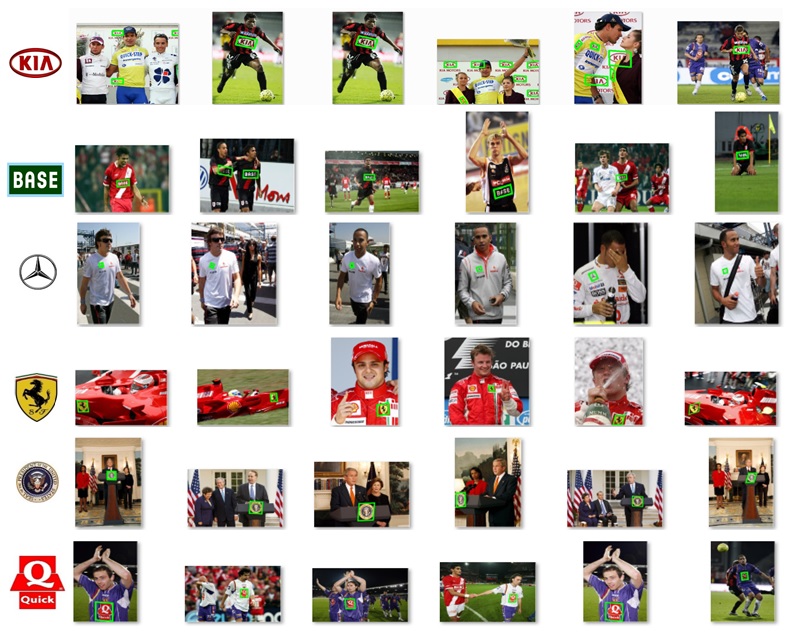}
	\end{center}
	\caption{Top six retrieved images with the object localization (highlighted in green color) for six different query logos:  Kia, Base, Mercedes, Ferrari, President, and Quick. The visual word vocabulary size is 1 million.}
	\label{Top_ret_images}
\end{figure*}

\begin{figure*}[t!]
	\begin{center}
		\includegraphics[width=0.75\textwidth,height = 0.18\textheight]{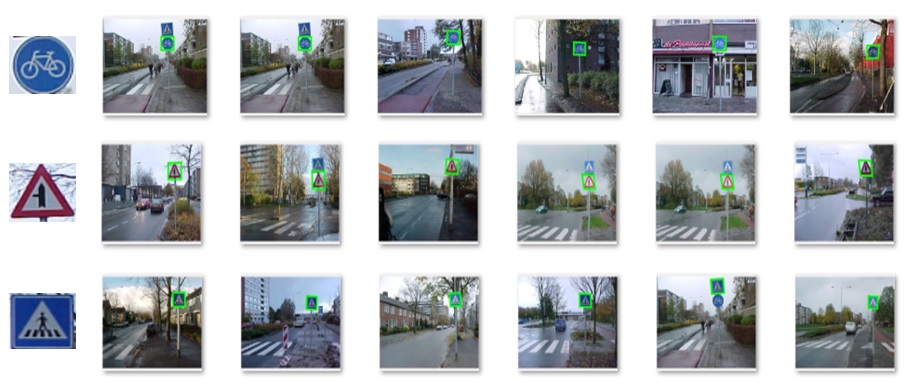}
	\end{center}
	\caption{Top six retrieved images with the object localization (highlighted in green color) for three different query traffic signs: bike, crossing, and pedesterian. The visual word vocabulary size is 10000.}
	\label{Top_ret_images1}
\end{figure*}

\indent Fig. \ref{Top_ret_images} illustrates the top retrieved images by the proposed SCFT for six different query logos. The visual word vocabulary size used here is 1 million. As observed from Fig. \ref{Top_ret_images}, the proposed SCFT is effective in the localization of multiple instances of an object with varying dimensions. This is attributed to the robust detection of similar geometric structures between the query and the database image. Fig. \ref{Top_ret_images1} illustrates the top retrieved images by the proposed SCFT for 3 different traffic signs. The visual word vocabulary size used here is 10000. It can be observed that the proposed SCFT is able to effectively retrieve the relevant images.

\indent The Average computational time obtained by the proposed SCFT is 15.8 seconds for the eleven query logos in the Belgalogos dataset while for RANSAC \cite{Sinduja}, it is 27.5 seconds. The computational time includes query feature extraction, similarity scoring, and object localization. Top 100 images are used for evaluation. The proposed algorithm is implemented using MATLAB on a laptop (2GHz Intel Core i7-4510U, 16GB RAM).

\section{Conclusion}
In this paper, a new Structural Composite Feature Triangulation has been proposed for robust detection of similar composite structures between the query and the database image. The results show that the proposed SCFT method is able to mine and detect robust Composite Triangulations which help in the localization of multiple instances of an object with varying dimensions. Further, it can be observed that the proposed Structural Composite Feature Triangulation has shown improvement in the retrieval performance when compared with that achieved by RANSAC, FGR, PGM, and DT for the Belgalogos dataset. This shows the benefits of capturing similar structures between the query and the database image for robust Geometric Verification. In the future work, the proposed SCFT will be evaluated on diverse and large scale datasets. Next, Convolutional Neural Network (CNN) features will be integrated with SIFT features to further improve the retrieval performance. 

\bibliographystyle{splncs04}

\end{document}